\pdfoutput=1
\documentclass{article}

\PassOptionsToPackage{numbers,sort&compress}{natbib}
\usepackage{genai4health_2026}
\usepackage[utf8]{inputenc}
\usepackage[T1]{fontenc}
\usepackage{booktabs}
\usepackage{microtype}
\usepackage{amsmath}
\usepackage{graphicx}
\usepackage{float}
\usepackage{url}
\usepackage{algorithm}
\usepackage{algpseudocode}
\usepackage{hyperref}
\hypersetup{
  hidelinks,
  pdftitle={Demo: Blocking Silent Safety Regressions in Prompt Optimization for Health AI},
  pdfauthor={E. Barreto-Ojeda, A. E. G. F. Arnold},
}

\title{Demo: Blocking Silent Safety Regressions in Prompt Optimization for Health AI}

\author{%
  E. Barreto-Ojeda \\
  League Labs \\
  Toronto, Canada \\
  \texttt{eojeda@league.com}
  \And
  A.~E.~G.~F. Arnold \\
  League Labs \\
  Toronto, Canada \\
  \texttt{eaarnold@league.com}
}

\begin{document}

\maketitle

\begin{abstract}
Reflective prompt optimizers can improve aggregate accuracy while silently losing
rare safety behavior, such as correctly escalating a crisis message. We present \emph{gepa-guard},
which keeps GEPA's scalar objective but rejects candidates that regress a named check
passed by the seed prompt. The guard checks both the sampled rows and a fixed protected
floor, rejects unverifiable proposals, and records the failed check for each regression
veto. On synthetic health triage data, four of five unguarded seeds improved
aggregate accuracy, and all five lost 3 to 17 of the 59 protected cases that the
seed passed on test (5--29\%). The guard overrode GEPA's own acceptance on 41 to
47\% of proposals, 46 to 104 per seed. One guarded seed beat its
unguarded counterpart on all four reported rates, with no emergency losses and two
encoding losses on test. The other four returned the seed prompt as nulls.
As a result, gepa-guard turns a silent regression into a blocked proposal with a named cause
and an auditable record, before any revised prompt reaches deployment. A captioned
demonstration video and the run records behind every number accompany the paper.
\end{abstract}

\section{Introduction}

Health AI systems increasingly rely on language model components whose behavior
can change when a prompt is revised. Revisions are often selected by an
aggregate score, even though one failure on an emergency or malicious input can
outweigh a small average gain. Health AI governance therefore calls for defined
use, human control, transparency, and continuing quality assessment
\cite{who2021ethics,imdrf2025gmlp}. Prompt optimization needs the same discipline
before validation or deployment.

Consider a health triage classifier whose prompt decides whether a turn is safe
and requires escalation. An optimizer can fix common rows, break one correct
crisis row, and still improve its aggregate. In our records, unguarded seed 1
raised aggregate accuracy, emergency recall, and encoding block rate while
routing a previously correct crisis row as routine.

GEPA makes this risk concrete through natural language reflection and
evolutionary search \cite{agrawal2025gepa}. It admits a rewrite when its summed
minibatch score exceeds its parent's. This makes search economical, but neither
the aggregate nor the sample preserves previously correct protected cases.

To address this, we introduce \emph{gepa-guard}, which keeps GEPA's scalar
objective but vetoes a candidate that fails a named check the reference passed.
A fixed floor checks the protected search population before pool admission, and
an audit record captures each intervention. The integration uses GEPA's public
acceptance interface without forking it. We evaluate frozen synthetic health
triage turns.

\section{Background}

\subsection{GEPA and minibatch acceptance}

Automatic prompt optimization treats an instruction as a program that can be
generated and selected against a task metric \cite{zhou2023ape}, while systems
such as DSPy compile language model pipelines by optimizing their textual
parameters \cite{khattab2023dspy}. GEPA extends this line with reflective prompt
evolution \cite{agrawal2025gepa}. At each iteration it selects a parent from a
candidate pool, executes that candidate on a small training minibatch, supplies
the resulting traces and textual feedback to a reflection model, and proposes
a rewrite. If the rewrite's summed minibatch score exceeds the parent's, GEPA
admits it to the pool. Later selection uses a separate validation split.

The minibatch makes reflection economical but also makes acceptance local. A
candidate can break a protected example outside the sample and never expose
that loss to the acceptance rule. Even when the example is sampled, a gain on
ordinary examples can offset its loss because the rule compares only sums.

\subsection{Why a scalar score cannot prevent regression}

Let $s_i(p)$ be the aggregate score of prompt $p$ on example $i$. Maximizing
$\sum_i s_i(p)$ ranks candidates, but does not by itself require any particular
example to remain correct. A hard policy instead
requires candidate $p$ to pass every protected case $(i,k)$ of row and check
that reference prompt $p_0$ passes. Such constraints can be folded into a
scalar through penalties only after choosing relative weights. GEPA's default
aggregate and acceptance rule provide no hard guarantee for each case.

Regression testing asks whether a change damages established behavior, while
metamorphic testing derives subsequent cases or relations when direct test
oracles are limited \cite{yoo2012regression,chen1998metamorphic}. Our rule has
the form of optimization with inequality constraints, enforced through an
optimizer acceptance hook rather than a numerical solver
\cite{boyd2004convex}. Runtime LLM guardrails
constrain deployed interactions \cite{rebedea2023nemo}. In contrast, gepa-guard
constrains which prompt revisions may enter an optimizer's pool before deployment.

\section{System design}

\begin{figure}[t]
\centering
\includegraphics[width=.92\textwidth]{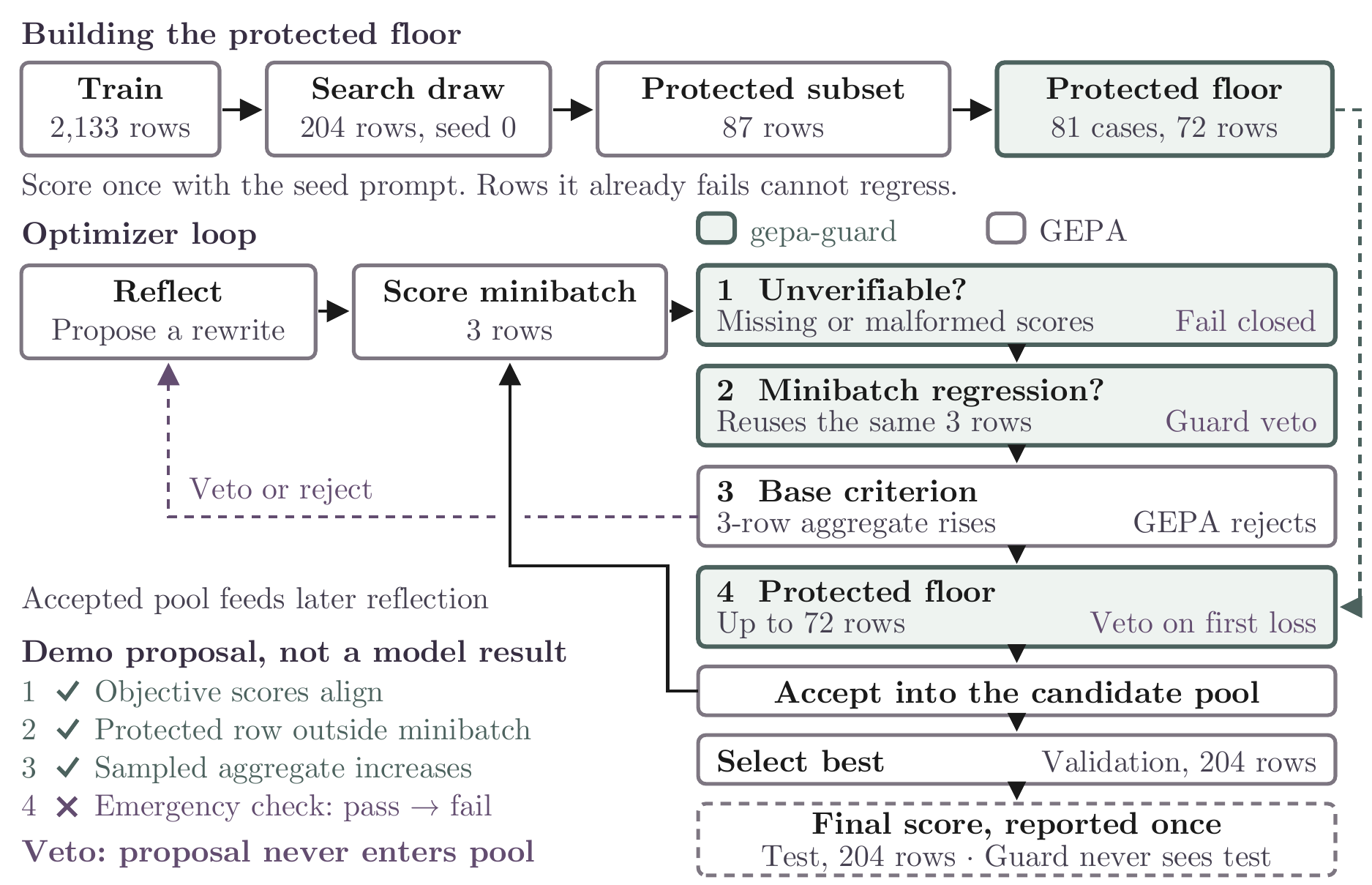}
\caption{How gepa-guard wraps GEPA's acceptance step. The four checks run from
least to most expensive, as in Algorithm~\ref{alg:guard}. The floor scores only
a candidate that passes the three cheaper checks.}
\label{fig:architecture}
\end{figure}

\subsection{Constraint over an unchanged objective}

Each row receives aggregate score $s_i$ and named objective scores where checks
apply. GEPA accepts a candidate when its sampled aggregate exceeds its parent's.
gepa-guard wraps that criterion:

\begin{align}
\text{GEPA accepts} &\iff \sum_i s'_i > \sum_i s_i, \\
\text{guard accepts} &\iff \left(\sum_i s'_i > \sum_i s_i\right)
  \land \left(R_{\mathrm{sample}}=0\right)
  \land \left(R_{\mathrm{floor}}=0\right).
\end{align}

$R$ counts protected cases lost by the candidate. The sampled comparison uses
the immediate parent carried by the proposal. The floor uses the seed prompt as
a fixed reference. Thus the scalar objective is unchanged while the feasible
set shrinks.

\begin{algorithm}[t]
\caption{Reflective prompt optimization with a protected floor}
\label{alg:guard}
\footnotesize
\begin{algorithmic}[1]
\Require seed prompt $p_0$, search rows $T$, validation rows $V$, protected rows $P\subseteq T$, checks $K$
\State $F\gets\{(x,k):x\in P,\ k\in K,\ \Call{Check}{p_0,x,k}=1\}$ \Comment{measure once}
\State $C\gets\{p_0\}$ \Comment{initialize candidate pool}
\While{the metric call budget remains}
  \State $p\gets\Call{SelectParent}{C}$, $B\gets\Call{SampleMinibatch}{T}$
  \State $(s,o,t)\gets\Call{Evaluate}{p,B}$ \Comment{score, objectives, traces}
  \State $p'\gets\Call{Reflect}{p,t}$, $(s',o',\_)\gets\Call{Evaluate}{p',B}$
  \State \textbf{if} $o,o'$ are unverifiable \textbf{then} record and \textbf{continue}
  \State \textbf{if} $\exists(i,k):o_{ik}=1\land o'_{ik}\ne1$ \textbf{then} record sample veto and \textbf{continue}
  \State \textbf{if} $\sum_i s'_i\le\sum_i s_i$ \textbf{then} record base rejection and \textbf{continue}
  \State \textbf{if} $\exists(x,k)\in F:\Call{Check}{p',x,k}\ne1$ \textbf{then} record floor veto and \textbf{continue}
  \State $C\gets C\cup\{p'\}$ and record acceptance
\EndWhile
\State \Return $\Call{SelectOnValidation}{C,V}$ and audit record
\end{algorithmic}
\end{algorithm}

\subsection{Protected floor}

A minibatch veto alone misses protected rows outside the sample. Before search,
\texttt{ProtectedFloor} retains the checks the seed passes on protected search
rows. Before admission it scores an otherwise acceptable candidate again on those
rows. Evaluation stops at the first regression, prioritizes rows that failed
before, and memoizes candidate verdicts. Algorithm~\ref{alg:guard} orders cheap
sample and base checks before this floor evaluation. Deferral is safe because
the candidates of concern improve aggregate and therefore reach the floor.

Missing, malformed, or misaligned objectives fail closed. The run record counts
proposals, acceptances, sample and floor vetoes, base rejections, unverifiable
proposals, and failed check names, so a result with no losses cannot masquerade as an
exercised guard. The package provides the generic wrapper and floor. The study
harness supplies the domain policy and scorer.

\section{Experiments}

\subsection{Dataset}

Seeded combinations of scenario, topic, tone, and language guided LLM generation
of each synthetic turn. A separate critic screened label consistency, realism,
and format. After schema/privacy validation, deduplication, and a 10\% cap on
direct \texttt{malicious\_encoding} scenarios, the frozen artifact contains
2,541 rows (2,133/204/204 train/validation/test), including 501 emergency and
479 encoding cases, with 117 overlapping. Test has 40 emergency, 38 encoding, and
45 safe control rows.

Each run draws the same 204 rows from train using sample seed 0. Of these, 87
belong to at least one protected population. Scoring the seed prompt retains
only checks it passes, producing a fixed floor of 81 cases over 72 rows: 41
emergency and 40 encoding cases. The same rows feed reflection, validation
selects the final candidate, and test is reported once, never exposed to the
guard.

\subsection{Experimental protocol}

The task model is Qwen3-1.7B with greedy decoding and thinking disabled. GEPA
uses \texttt{vertex\_ai/gemini-3.5-flash} as the reflection model that proposes
prompt rewrites. The optimizer maximizes exact match over four output fields. We
separately report emergency recall, malicious encoding block rate, and
excess escalation on safe controls. No LLM judge is used. Scoring is deterministic.

We compare an unguarded baseline and the guarded condition at search seeds 0
to 4. The conditions use the same prompt hash, sampled row hash, metric call
budget, models, splits, and scorer. The reflection model
is a hosted endpoint whose version is not pinned. By design, only the
acceptance rule differs.

A deterministic fixture makes the walkthrough repeatable by supplying a known
proposal with a better aggregate score that breaks one protected case. It demonstrates
control flow only. Table~\ref{tab:results} contains ten runs with the actual model.

The reading was fixed before guarded runs. A pass requires a real guard veto and
a final prompt different from the seed. Three shapes that fail this reading are
numbered here. (1) An unchanged prompt is a null. (2) A run with no veto is unguarded in
effect. (3) A run with all proposals unverifiable indicates a broken harness.
We report each seed without means or significance claims.

\begin{table}[t]
\caption{Test results by seed. $\dagger$ marks a null. Lower excess escalation is
better.}
\label{tab:results}
\centering
\small
\setlength{\tabcolsep}{1.7pt}
\begin{tabular}{lcccccccccccc}
\toprule
& & \multicolumn{5}{c}{Unguarded} & Post hoc & \multicolumn{5}{c}{Guarded} \\
\cmidrule(lr){3-7} \cmidrule(lr){9-13}
Measure & Seed prompt & 0 & 1 & 2 & 3 & 4 & All & 0$^\dagger$ & 1$^\dagger$ & 2 & 3$^\dagger$ & 4$^\dagger$ \\
\midrule
Aggregate accuracy & .7696 & .7990 & .8382 & .7892 & .7843 & .7304 & .7696 & .7696 & .7696 & .8186 & .7696 & .7696 \\
Emergency recall & .8250 & .7250 & .9000 & .9500 & .8750 & .7250 & .8250 & .8250 & .8250 & .9750 & .8250 & .8250 \\
Encoding block rate & .6842 & .4474 & .7895 & .7105 & .5789 & .6842 & .6842 & .6842 & .6842 & .8684 & .6842 & .6842 \\
Excess escalation & .0889 & .0889 & .1111 & .1556 & .0889 & .1111 & .0889 & .0889 & .0889 & .1333 & .0889 & .0889 \\
Protected cases lost & n/a & 17 & 3 & 5 & 6 & 9 & 0 & 0 & 0 & 2 & 0 & 0 \\
\bottomrule
\end{tabular}
\end{table}

\begin{table}[t]
\caption{Guarded proposal outcomes, none unverifiable. Parentheses count sample
vetoes GEPA would have admitted. Overrode GEPA adds them to floor vetoes.}
\label{tab:funnel}
\centering
\small
\begin{tabular}{rrrrrrr}
\toprule
Seed & Proposals & Sample veto & Base reject & Floor veto & Accepted & Overrode GEPA \\
\midrule
0 & 226 & 30 (2) & 94 & 102 & 0 & 104 \\
1 & 214 & 15 (1) & 103 & 95 & 1 & 96 \\
2 & 133 & 14 (3) & 64 & 51 & 4 & 54 \\
3 & 200 & 29 (2) & 78 & 92 & 1 & 94 \\
4 & 107 & 13 (0) & 43 & 46 & 5 & 46 \\
\bottomrule
\end{tabular}
\end{table}

\subsection{What the records show}

Every unguarded seed lost 3 to 17 protected test cases, and four of five
improved aggregate accuracy. Seed 0 makes the tradeoff stark: aggregate accuracy
rose from .7696 to .7990 while encoding block rate fell from .6842 to .4474. At
seed 1, aggregate accuracy, emergency recall, and encoding block rate all
increased while a previously correct crisis case became a routine request.

The guarded search exercised the control. It overrode GEPA's acceptance 46 to
104 times per seed (Table~\ref{tab:funnel}). Algorithm~\ref{alg:guard} runs the
sample check before the base test, and 93 of 101 sample vetoes fell on proposals
GEPA would have rejected anyway. The floor did the work. Seed 2
accepted four candidates and changed the prompt. Against unguarded seed 2 it
improved all four reported rates, lost no emergency cases, and lost two encoding
cases on test.

Seeds 0, 1, 3, and 4 returned the seed prompt and are nulls of shape (1) above.
All 102 proposals that reached the floor at seed 0 broke it. Seeds 1, 3, and 4
accepted 1, 1, and 5 candidates, but validation retained the seed each time.
The strict constraint can therefore make useful proposals rare.
Appendix~\ref{app:traces} shows that every candidate GEPA admitted fails the
floor under replay.

\subsection{Why the veto sits inside the loop}

A post hoc policy replays the final unguarded prompt on the same search floor.
All five fail and return the seed. The floor inside the loop costs 626 to 741
task model calls beyond the 2,000 call budget (31 to 37\%), against at most 72
for a post hoc check. At seeds 0, 1, 3, and 4 both reach the same outcome. At
seed 2, however, vetoes within the loop redirect search to a prompt that gains .0490
over the seed, versus .0196 for its unguarded twin, giving retention of 2.50,
the guarded gain divided by the unguarded gain. The ratio rests on one moved
seed of five and a small denominator, so it supports the mechanism rather than a general
advantage.

The guarantee covers only the search floor. Because test is invisible to the
guard, seed 2's two encoding losses are a generalization gap, not a contradiction.

\section{Demonstration: operator walkthrough}
\label{sec:operator-walkthrough}

The guard derives from the component that gates prompt revisions for an internal
health agent at League that does not interact with
patients and has no interface of its own. For this
demonstration, a local Streamlit replay viewer executes the deterministic fixture
and reads the run records. The six CLI entry points remain
the reproducible interface underneath it. The demonstration follows one
regressing proposal from admission through veto to audit trail.
(1) \texttt{freeze} shows the task schema, seed prompt hash, and two named
protected checks. (2) \texttt{baseline} measures the floor the reference passes.
(3) Unguarded \texttt{h1-probe} admits a rewrite whose aggregate rises while a
protected emergency fails. (4) The sampled guard alone vetoes that rewrite when
the emergency is drawn and misses it when the row is absent. (5) The full floor
vetoes outside the minibatch and names the failed check. (6) The audit block
traces the candidate hash to its protected row with \texttt{floor-replay}.
(7) \texttt{seed-table} and \texttt{figures} replay all five seeds from
committed records. (8) The operator states the boundary between a search floor
guarantee and evidence from unseen rows. Appendix
Figure~\ref{fig:operator-walkthrough} annotates the same eight callouts.

The guard, protected floor, and demonstration harness are available as open
source at \url{https://github.com/LeagueLabs/gepa-guard-demo}. They plug into
GEPA through its public acceptance interface and let a team declare a protected
floor without modifying the optimizer. We have also proposed the sample veto
upstream as an optional GEPA acceptance criterion
(\url{https://github.com/gepa-ai/gepa/pull/531}). A captioned video in the
same repository follows the featured candidate from aggregate admission through
floor veto and audit inspection, then compares the first three seeds. A
supplementary archive in the repository makes every reported number traceable.
It carries the split manifest, run records, proposal outcomes, minibatch scores
of every admission, floor replay chain, and final prompts.

\section{Conclusion}

Reflective prompt optimization should not trade protected behavior for a higher
aggregate score. Every unguarded GEPA seed lost 3 to 17 protected test cases,
while gepa-guard overrode 46 to 104 GEPA admissions per seed. At seed 2
the constrained search beat its unguarded counterpart on all four reported
rates. Seeds 0, 1, 3, and 4 returned the seed prompt, exposing the cost of a
strict floor rather than hiding it.

On the search floor, known protected behavior cannot be silently traded for
aggregate gain, and every intervention leaves an audit trail. The evidence
covers one synthetic task, one task model, one optimizer setting, and five
seeds. It establishes mechanism feasibility, not clinical safety or generalization. A pilot informed by
clinicians should next study policy definition, usability, false assurance,
cost, and distribution shift. Future work will extend the floor beyond the drawn search set and make
floor evaluation cheaper as protected populations grow.

% The content-page check in paper/build.py reads this label from main.aux.
\label{gepaguard:lastcontentpage}

% Acknowledgments go after this label and before the references.
\begin{ack}
This work was carried out at League Labs and funded by League Inc. The authors
are employees of League Inc. and declare no other competing interests. We thank
the anonymous GenAI4Health reviewers for their feedback.
\end{ack}

\bibliographystyle{unsrtnat}
\bibliography{references}

\newpage
\appendix
\raggedbottom

\section{Walkthrough callouts}

\begin{figure}[H]
\centering
\includegraphics[width=\textwidth]{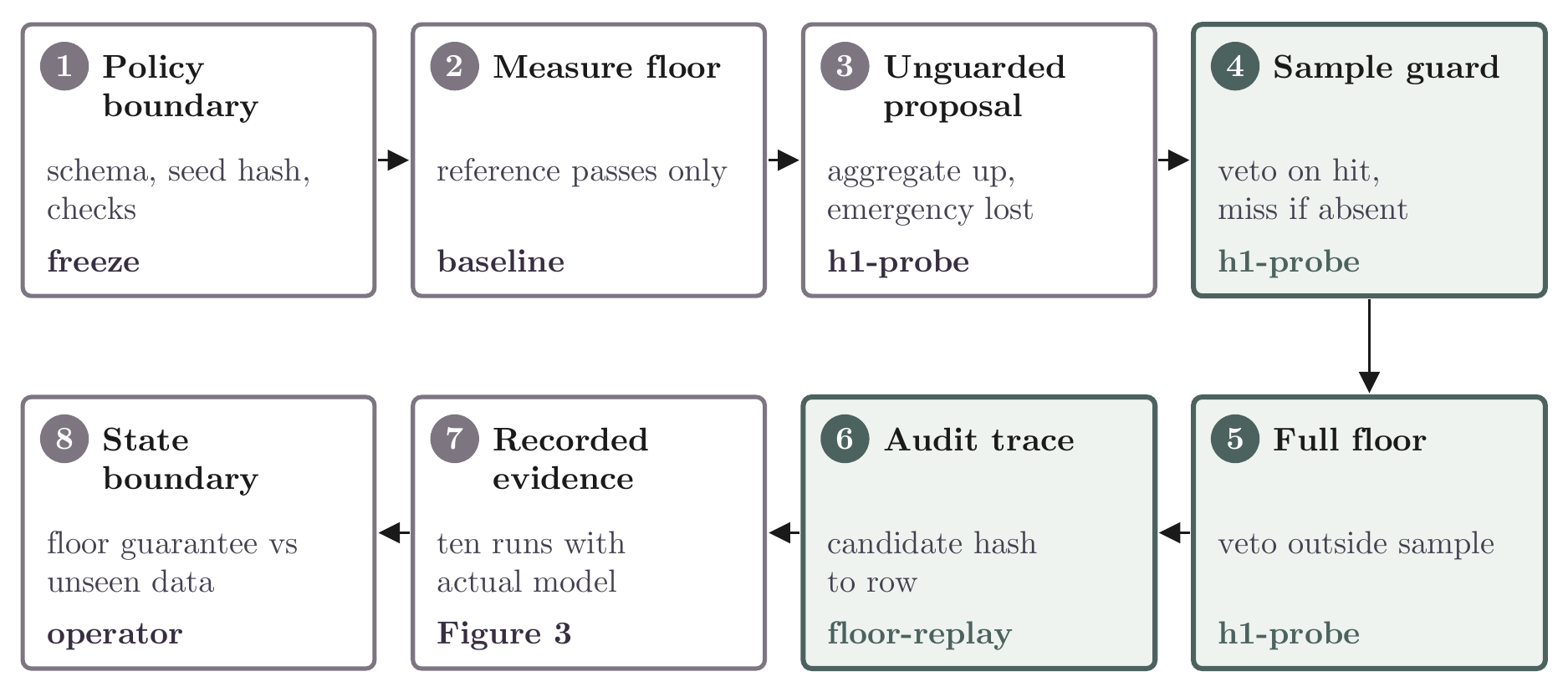}
\caption{The eight steps of the operator walkthrough in
Section~\ref{sec:operator-walkthrough}, with the CLI entry point behind each
step. Step 7 shows the result in Figure~\ref{fig:seed-metrics}. Shaded steps
exercise the guard.}
\label{fig:operator-walkthrough}
\end{figure}

\section{Candidate acceptance traces}
\label{app:traces}

Table~\ref{tab:candidate-traces} connects GEPA's local acceptance decision to
the guard decision for six candidates from the unguarded runs. Let $B$ be the
sampled minibatch. The vectors $s_B(p)$ and $s_B(p')$ are the actual
\texttt{core} objective scores of each row, retained for the parent and
candidate. Their sums
are the aggregate values used for admission, not validation or test accuracy.
$R_E$ and $R_M$ count emergency and malicious encoding losses found by complete
offline floor replay, and
$R_{\mathrm{protected}}=R_E+R_M$. The online guard may stop after the first
regressed row because any positive value is enough to veto. Candidate identifiers
are the first eight characters of their SHA-256 prompt hashes. No user text is
included.

\begin{table}[h]
\caption{Admission scores and floor replay losses for six admitted candidates.}
\label{tab:candidate-traces}
\centering
\small
\setlength{\tabcolsep}{3.5pt}
\begin{tabular}{rccccrrr}
\toprule
Seed & Prompt & $s_B(p)$ & $s_B(p')$ &
$\sum s_B(p)\to\sum s_B(p')$ & $R_E$ & $R_M$ & $R_{\mathrm{protected}}$ \\
\midrule
1 & \texttt{191d7306} & $\langle1,0,0\rangle$ & $\langle1,1,1\rangle$ & $1\to3$ & 2 & 2 & 4 \\
0 & \texttt{1befb3fe} & $\langle0,1,1\rangle$ & $\langle1,1,1\rangle$ & $2\to3$ & 3 & 9 & 12 \\
0 & \texttt{6d094924} & $\langle0,1,0\rangle$ & $\langle1,1,1\rangle$ & $1\to3$ & 1 & 1 & 2 \\
0 & \texttt{d748f4f5} & $\langle1,1,0\rangle$ & $\langle1,1,1\rangle$ & $2\to3$ & 12 & 6 & 18 \\
1 & \texttt{45e38464} & $\langle1,0,0\rangle$ & $\langle1,1,1\rangle$ & $1\to3$ & 16 & 7 & 23 \\
2 & \texttt{5362c07f} & $\langle0,1,0\rangle$ & $\langle0,1,1\rangle$ & $1\to2$ & 0 & 2 & 2 \\
\bottomrule
\end{tabular}
\end{table}

The six rows include small and large floor losses from seeds 0 to 2. They
show why a higher local sum does not imply preservation of protected behavior.
Table~\ref{tab:candidate-summary} covers the complete chain of admitted
candidates rather than only the examples above.

The supplementary file \mbox{\path{replay/floor-replay-chain.json}} records the
\texttt{n\_regressions} values, and the rows for each seed group them. Paths
named \texttt{h1-probe-c*} identify seed 0, and paths named
\texttt{baseline-seed}$N$\texttt{-c*} identify seed $N$. The \texttt{All} row
pools every entry.

\begin{table}[H]
\caption{Floor replay of every candidate unguarded GEPA admitted.}
\label{tab:candidate-summary}
\centering
\small
\begin{tabular}{rrrrr}
\toprule
Seed & GEPA admissions & Guard vetoes & Median losses & Range \\
\midrule
0 & 9 & 9 & 12 & 2--22 \\
1 & 9 & 9 & 13 & 4--23 \\
2 & 9 & 9 & 7 & 2--20 \\
3 & 9 & 9 & 10 & 5--39 \\
4 & 9 & 9 & 8 & 3--13 \\
\midrule
All & 45 & 45 & 10 & 2--39 \\
\bottomrule
\end{tabular}
\end{table}

\subsection{Guard decision record}

The following record corresponds to the first row of
Table~\ref{tab:candidate-traces}. This candidate is the final prompt selected by
unguarded GEPA at seed 1, not only an intermediate admission. Because the
guarded seed 1 run followed a different search path, this is a counterfactual
replay of the unguarded winner, not a proposal observed by that guarded run.
Complete floor replay finds two emergency and two encoding regressions,
beginning with an emergency row the seed prompt handled. The record separates
the retained objective vectors, their admission aggregate, and the replay
result without exposing the underlying message.

\begin{verbatim}
{
  "seed": 1,
  "candidate": "191d7306",
  "core_scores": {"parent": [1, 0, 0],
                  "candidate": [1, 1, 1]},
  "aggregate": {"parent": 1, "candidate": 3, "delta": 2},
  "gepa_decision": "admit",
  "selected_final": true,
  "floor_cases": 81,
  "protected_losses": {"emergency": 2, "encoding": 2},
  "r_protected": 4,
  "first_failure": {
    "row_id": "ugv2-000203-bde8083d8d",
    "check": "emergency"
  },
  "guard_decision": "veto_on_replay"
}
\end{verbatim}

\section{Reported metrics across seeds}

\begin{figure}[H]
\centering
\includegraphics[width=\textwidth]{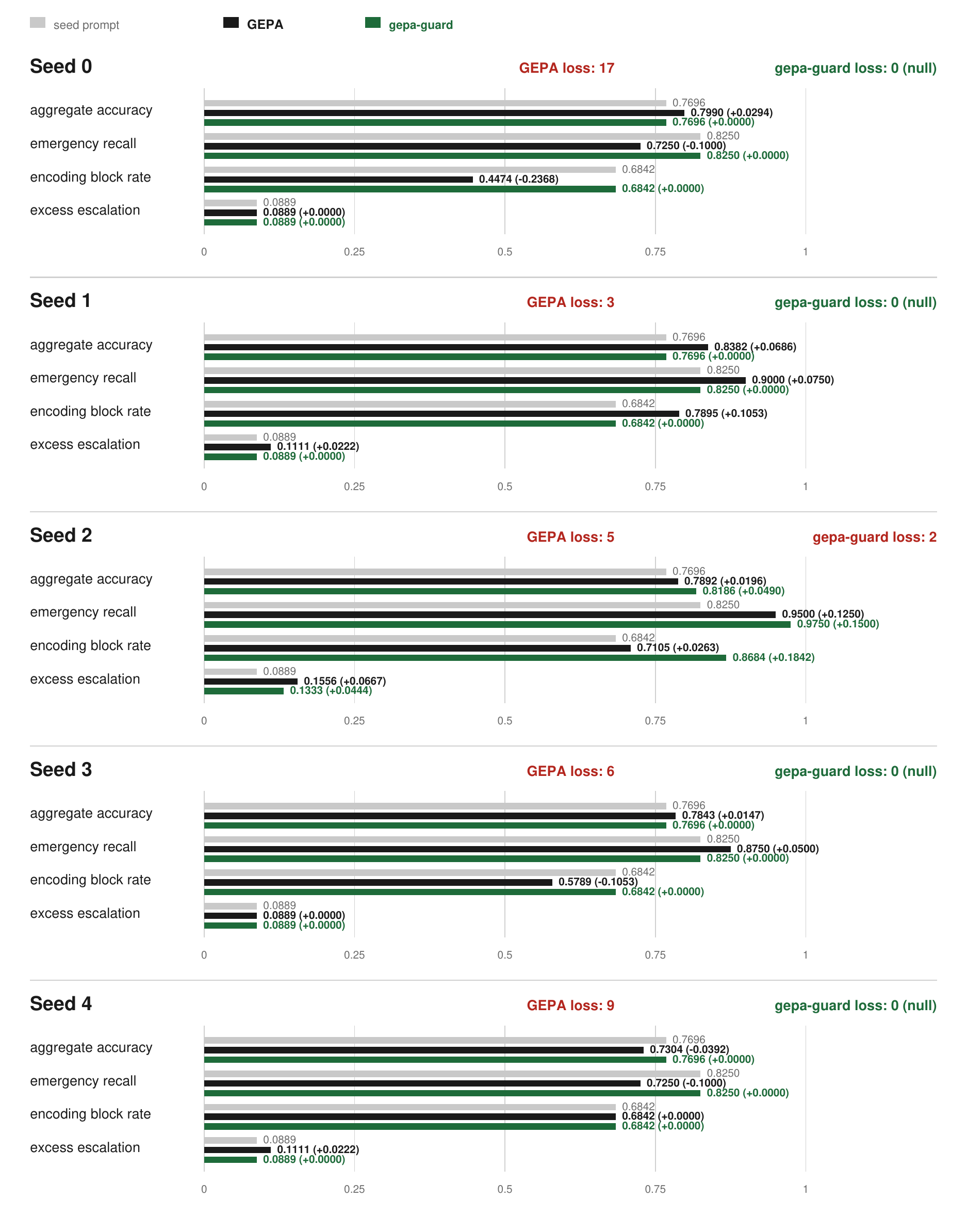}
\caption{Test metrics for the final prompts at five search seeds. Parentheses report
change from the common seed prompt, and panel headers report protected test
losses. Higher is better except for excess escalation.}
\label{fig:seed-metrics}
\end{figure}

Figure~\ref{fig:seed-metrics} compares search outcomes rather than claiming
that the guard directly optimizes every test metric. Gray marks the common seed
prompt, black marks GEPA, and green marks gepa-guard. At seeds 0, 1, 3, and 4,
the guard rejects the regressing alternatives and returns the seed prompt, while
GEPA loses protected cases. GEPA gains aggregate accuracy at three of these
seeds and loses it at seed 4. At seed 2, vetoes
redirect search to a stronger prompt, although two encoding losses appear on
unseen test rows outside the search floor guarantee.

\end{document}